\documentclass[letterpaper, 10 pt, conference]{ieeeconf}  

\IEEEoverridecommandlockouts                              
\usepackage{diagbox}
\usepackage{color}
\usepackage{times}
\usepackage{epsfig}
\usepackage{tabularx}
\usepackage{amssymb}
\usepackage{bbm}

\usepackage{mathtools}
\usepackage{mathabx}
\usepackage[misc]{ifsym}
\usepackage{svg-extract}
\let\labelindent\relax
\usepackage{enumitem}
\usepackage{calc}
\usepackage{microtype}
\usepackage{amsmath}
\usepackage{graphicx}
\usepackage{subcaption}

\usepackage{caption}
\usepackage{multirow}
\usepackage{booktabs,colortbl,hhline,mathtools,makecell}
\usepackage{bm}

\usepackage{booktabs}
\usepackage{siunitx}
\usepackage{rotating}
\usepackage{svg}
\usepackage{microtype}

\usepackage[utf8]{inputenc}
\usepackage{booktabs}
\usepackage{tabularx}
\usepackage{amsmath}

\usepackage{xcolor}

\usepackage{xcolor}

\usepackage[colorlinks]{hyperref}  

\title{\bf 
A Protocol-Based Diagnostic Flexibility Profile for Mobile Service Robots
}

\author{}
\author{Pranav Pandey \and Ramviyas Parasuraman \and Prashant Doshi
 \thanks{The authors are with the School of Computing, University of Georgia, Athens, GA 30602, USA. 
 Author emails: {\small \{pranav.pandey,ramviyas,pdoshi\}@uga.edu}}
 \thanks{Research was sponsored by the DEVCOM Analysis Center and was accomplished under Cooperative Agreement Number W911NF-22-2-0001.}
 }

\begin{document}

\maketitle

\begin{abstract}
Mobile service robots must adapt when physical constraints, navigation conditions, task priorities, and communication needs change during deployment. Overall metrics such as mission success and completion time do not reveal which system layer limits the adaptation. This paper introduces a novel multi-dimensional flexibility index ({\em MDFI}), a protocol-based diagnostic profile that scores normalized metrics across four relevant dimensions: physical, navigation, task, and interaction. By retaining dimension-level profiles rather than aggregating to mission outcomes, {\em MDFI} reveals which system layer limits adaptation while preserving cross-dimensional coupling. We evaluate {\em MDFI} in three stages. A hospital logistics study in simulation using a mobile robot shows dimension-specific capability losses and distinct navigation performance patterns. Ten physical robot trials of simulated medical evacuation show that the same scoring index operates on native robot logs under real sensor noise and timing variance. In a separate physical-navigation dataset comprising 165 robot trials and 302 questionnaire submissions from 53 participants, higher navigation flexibility scores were positively associated with perceived trust ($p=0.022$). These results support {\em MDFI} as a diagnostic tool for identifying adaptation bottlenecks across simulation and physical evaluations, with external evidence that its navigation scores relate to human-perceived trust.
\end{abstract}


\section{Introduction}

Mobile robots can complete the same mission while differing in flexibility. Here, flexibility means the ability to adjust morphology, motion behavior, task plan, or interaction behavior in response to environmental, task, or human changes during deployment. A hospital robot may reach its destination, yet encounter operational limitations in navigation recovery, task adaptation, and coordination under changing conditions~\cite{rondoni2024navigation}. Mission success and completion time generally collapse these distinct limitations into a single outcome and therefore may not identify which system function limited adaptation~\cite{armstrong2023smarter,yokoyama2021sct}. This diagnostic gap motivates the evaluation of flexibility in the physical, navigation, task, and interaction functions through which adaptation occurs.

Existing benchmarks evaluate these functions largely in isolation. Navigation benchmarks such as BARN standardize environments and navigation metrics~\cite{perille2020benchmarking}; HRI research evaluates delegation and team dynamics~\cite{ma2022metrics}; and manufacturing studies examine scheduling and task planning~\cite{murali2020deployment}. These approaches are valuable individually, but they do not generally provide a diagnostic profile that localizes which system function limits adaptation during a multi-layer mission. Following RoCKIn's principle of evaluating integrated tasks alongside individual functionalities~\cite{ziafati2016rockin}, we address this gap with a shared {\em protocol} that specifies required capabilities and acceptable performance standards without prescribing how the robot achieves them.
    
\begin{figure}[t]
    \centering
    \includegraphics[width=0.90\linewidth]{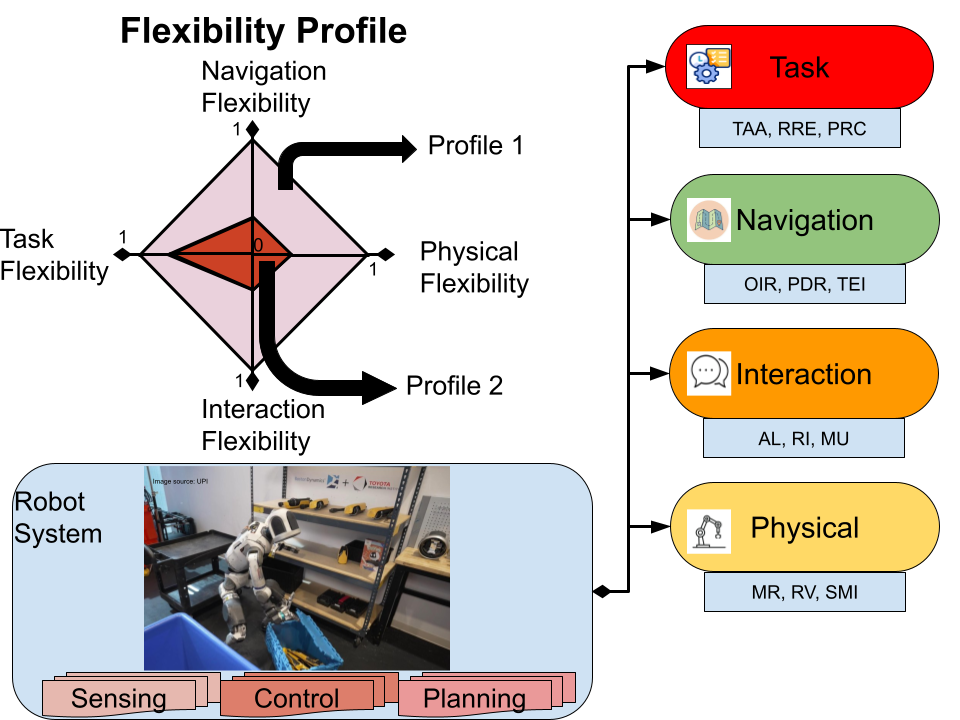}
    \caption{\small {\em MDFI} overview. Logs from the robot sensing, control, planning, and communication subsystems are converted into normalized metrics and aggregated into four-dimensional scores. The four scores form the diagnostic profile for comparing robot configurations under a shared protocol and can be combined into an overall index.}
    \label{fig:robot_flex}
    \vspace{-5mm}
\end{figure}

We present a novel multi-dimensional flexibility index, ({\em MDFI}), a protocol-conditioned diagnostic profile for operational flexibility of mobile service robots. Rather than rewarding mere adaptation occurrence, {\em MDFI} evaluates whether adaptation meets stated requirements in the protocol. This requires explicitly defining when adaptation is necessary, distinguishing between adaptation that solves a problem and changes that do not address the requirements. See Fig.~\ref{fig:robot_flex} for an overview of the protocol structure. Specifically, this paper offers three contributions centered on {\em MDFI}. 
\begin{enumerate}[leftmargin=*]
\item A protocol specification linking domain requirements and protocols to adaptation events, observable measurements, scoring anchors, and gates. 
\item An integrated 4D profile that preserves physical, navigation, task, and interaction bottlenecks, rather than collapsing them into aggregated mission outcomes. 
\item Staged evaluation of targeted capability interventions and controlled navigation design changes.
\end{enumerate}

Rather than asking whether a mission has been completed, {\em MDFI} allows us to ask which system function prevents meeting workflow requirements and whether a targeted change resolves that bottleneck. This enables systematic identification of adaptation limitations and lets us verify that interventions address intended deficiencies.

\section{Related Work}

Flexibility is widely recognized as important for robust robot behavior. However, it is defined and measured differently across robotics communities~\cite{Steinfeld2006Common,Thumm2024ICRA}. Across application domains, flexibility manifests differently: manufacturing emphasizes task re-planning~\cite{murali2020deployment}, human-robot collaboration studies role switching and adjustable autonomy~\cite{ma2022metrics}, multi-robot teaming examines task reallocation~\cite{kruijff2014designing,kruijff2015tradr}, and clinical settings require adaptive communication~\cite{taylor2019coordinating,taylor2024towards}. Hardware platform research addresses morphological constraints~\cite{kataoka2013hermetically,dubowsky1991dynamic}. Together, these studies establish that flexibility is a system-level property. Yet, each domain focuses on one layer at a time, and evaluations do not reveal which specific robot subsystem limits adaptation during complex multi-layer missions.

On the other hand, standardized testing emphasizes diagnostic decomposition: RoCKIn~\cite{ziafati2016rockin} separates integrated task benchmarks from functionality-level tests, while BARN~\cite{perille2020benchmarking} benchmarks navigation across standardized environments of varying difficulty. Related capability tests~\cite{jacoff2011tests} and embodied-navigation protocols~\cite{anderson2018evaluation,yokoyama2021sct} likewise use structured metrics and safety constraints beyond pass/fail outcomes~\cite{behnke2023roboevalaugmented,wang2025roboeval}. These approaches establish the principle that capability testing should decompose system performance rather than report only end-to-end outcomes.

{\em MDFI} addresses this gap by organizing measurements from multiple domains (e.g., manufacturing, navigation, hardware, and human-robot interaction) into one diagnostic profile under a new shared protocol. The task and interaction dimensions are motivated by collaborative robot adaptation~\cite{murali2020deployment,maderna2022flexible,miller2007delegation,taylor2019coordinating,taylor2024towards}. The practical utility of {\em MDFI} comes from its isolation of adaptation bottlenecks across all four dimensions simultaneously, helping reveal the system functions that prevent a robot from meeting the protocol and whether a targeted change resolves that specific limitation.
Moreover, we plan to release a ROS-based API that provides a protocol implementation for reproducibility and use by the community.


\section{A Multi-Dimensional Flexibility Index}
\label{sec:mdfi}

{\em MDFI} is a protocol-conditioned diagnostic profile scored from robot behavior logs. It evaluates flexibility across physical, navigation, task, and interaction dimensions, reporting where a robot satisfies or falls short of given domain adaptation requirements, rather than summarily reducing performance to a single score.

\subsection{Foundation and Dimensions}

A domain protocol defines the adaptation requirements through three components:
$\mathcal{P} = (\mathcal{R}, \mathcal{U}, \mathcal{G})$.
Here, $\mathcal{R}$ specifies the capabilities and adaptation functions required by the domain task(s) and thereby determines which dimensions and metrics are active; $\mathcal{U}$ defines the performance standards, anchors, and normalization scales used to score the metrics; and $\mathcal{G}$ defines pass/fail gates for minimum requirements. Active metrics are grouped by the adaptation function into the physical, navigation, task, and interaction dimensions, whose scores form the {\em MDFI} diagnostic profile. The protocol therefore determines what is evaluated and how performance is interpreted, while instrumentation, log extraction, implementation, and repetition count remain methodological choices. Once instantiated, the same protocol semantics are retained across the configurations.

This formulation follows two principles. First, adaptation must occur on the time scale required by the task~\cite{yokoyama2021sct}; a correct but excessively delayed response does not fully satisfy the protocol. Second, flexibility requires changing physical state, navigation behavior, task plan, or interaction response when the current choice is ineffective~\cite{miller2007delegation}. The present evaluation therefore scores required adaptation and its execution quality, whereas identifying unnecessary or redundant adaptation is left to future work. Protocol-specific timing scales allow the domains to define what constitutes acceptable responsiveness.

We propose four dimensions for {\em MDFI} to represent distinct adaptation functions. 
\begin{itemize}
    \item \textbf{Physical flexibility} concerns body configuration or mechanical behavior needed to satisfy physical constraints; 
    \item \textbf{navigation flexibility} concerns maintaining movement progress and recovering efficient motion under environmental disturbance; 
    \item \textbf{task flexibility} is about adapting plans when mission requirements change; and 
    \item \textbf{interaction flexibility} pertains to always responding to humans using required communication channels. 
\end{itemize}These dimensions are reported individually for diagnosis but are not assumed to be independent: changes in one layer can affect downstream navigation, task timing, or interaction. A given protocol activates only the dimensions and adaptation processes required by the domain.

Each dimension is scored via metrics which are normalized between $[0,1]$, with larger values indicating better protocol satisfaction. Scoring functions map raw measurements to dimensionless, bounded, and monotonic scores relative to protocol-defined references. Log-ratios in metrics represent proportional range changes across robots of different scale; exponential penalties provide smooth degradation with excess time or distance; and success--latency protocols require both reliability and timely response. Throughout, an $\epsilon>0$ prevents zero denominators. For the success--latency metrics, 
if no required event succeeds, the metric is defined as zero, and successful-event latency is not evaluated. Within each dimension, complementary metrics distinguish range from correct use, efficiency from recovery, response timing from plan quality, and interaction latency from communication coverage,  followed by dimension-level aggregation.

\subsection{Physical Dimension Metrics}

Physical flexibility is the ability to change body configuration or mechanical compliance to satisfy the protocol~\cite{yim2007modular}. A robot may know what to do but still fail if its body cannot fit into required spaces or provide required physical morphology. The protocol specifies which physical adaptations the domain needs and sets performance standards for each.

\begin{itemize}[leftmargin=*]

\item \textbf{Morphological range (MR)} measures whether the robot achieves the size change required by the domain. The protocol specifies a required size change ratio $M > 1$. The MR metric is defined as 
\begin{equation}
\begin{aligned}
MR = \min\left(\frac{\ln(\sigma_{\max} / \sigma_{\min})}{\ln(M)}, 1\right)
\end{aligned}
\label{eq:mr}
\end{equation}
where $\sigma_{\min}$ and $\sigma_{\max}$ are the smallest and largest body sizes achieved. 
The log-ratio measures proportional rather than absolute size change, making the score independent of the robot's nominal scale. Reaching the required ratio gives $MR=1$; no size change ($\sigma_{\max} = \sigma_{\min}$) gives $MR=0$.

\item \textbf{Reconfiguration versatility (RV)} measures whether the robot reaches each required configuration at the right moment in the mission. MR shows whether the range exists; RV measures whether each configuration is used in a timely manner. The protocol specifies which configurations are needed and when.
\begin{equation}
RV = \frac{\sum_{i=1}^{n_{\mathrm{req}}}\omega_i\chi_i}{\sum_{i=1}^{n_{\mathrm{req}}}\omega_i},
\label{eq:rv}
\end{equation}
where $n_{\mathrm{req}}$ is the number of required configurations, $\chi_i\in[0,1]$ is the fraction of required times configuration $i$ is achieved when needed, and $\omega_i>0$ is its protocol-defined importance. 

\item \textbf{The Stiffness modulation index (SMI)} measures whether the robot provides the stiffness range required by the protocol while maintaining the commanded stiffness~\cite{hogan1984impedance,vanderborght2013variable}. The protocol specifies the required stiffness range and allowable stiffness deviation. SMI is defined as \begin{equation}
\begin{aligned}
\delta_k &= \operatorname{median}_t\left|k_{\mathrm{meas}}(t)-k_{\mathrm{cmd}}(t)\right|,\\SMI &= \min\left(\frac{\ln(k_{\max}/k_{\min})}{\ln(k^{\mathrm{des}}_{\max}/k^{\mathrm{des}}_{\min})},1\right)\min\left(\frac{\delta_k^{\mathrm{allow}}}{\delta_k+\epsilon},1\right),\end{aligned}
\label{eq:smi}
\end{equation} 
where $k_{\min}$ and $k_{\max}$ are the achieved stiffness limits, $k^{\mathrm{des}}_{\min}$ and $k^{\mathrm{des}}_{\max}$ define the required range, $\delta_k$ is the median absolute stiffness deviation, and $\delta_k^{\mathrm{allow}}$ is the protocol-defined allowable deviation. The log-ratio scores proportional stiffness range; the second factor gives full credit within the allowed deviation and proportionally less beyond it. A high SMI requires both sufficient range and acceptable stiffness deviation.
\end{itemize}

\subsection{Navigation Dimension Metrics}

Navigation flexibility is the ability to maintain progress and recover efficient motion when obstacles appear~\cite{anderson2018evaluation,yokoyama2021sct}. The protocol specifies which navigation challenges the domain expects and what recovery performance is acceptable.

\begin{itemize}[leftmargin=*]

\item \textbf{Trajectory efficiency index (TEI)} measures travel efficiency by comparing actual distance with a fixed collision-free reference defined by the protocol:
\begin{eqnarray}
\begin{aligned}
TEI = \exp\left(-\lambda(\rho-1)\right); \rho = \max\left(1,\; \frac{d_{\mathrm{act}}}{d_{\mathrm{ref}}+\epsilon}\right), 
\end{aligned}
\label{eq:tei}
\end{eqnarray}
where $d_{\mathrm{act}}$ is traveled distance and $d_{\mathrm{ref}}$ is the collision-free reference distance frozen before goal dispatch. Setting $\rho\geq1$ keeps $TEI\leq1$, longer travel reduces the score exponentially, with $\lambda$ controlling how strongly excess distance lowers the score.

\item \textbf{Obstacle interaction responsiveness (OIR)} measures how reliably and quickly the robot recovers after obstacles appear. The protocol specifies the recovery-time normalization scale $\tau_t$. OIR is defined as

\begin{equation}
\begin{aligned}
OIR = \left(\frac{1}{N_{\mathrm{dist}}}\sum_{j=1}^{N_{\mathrm{dist}}} s_j\right) 
\times \exp\left(-\widetilde{\Delta t}/\tau_t\right), \\
\widetilde{\Delta t} = \operatorname{median}(\Delta t_j \mid s_j=1),
\end{aligned}
\label{eq:oir}
\end{equation}
where $N_{\mathrm{dist}}$ is the number of disturbances, $s_j$ indicates successful recovery, and $\Delta t_j$ is recovery time. Combining recovery success with response time prevents fast but unreliable recovery from scoring highly; if none succeeds, $OIR=0$.

\item \textbf{Path deviation robustness (PDR)} measures whether the robot returns to efficient routing after recovery. The protocol specifies the post-recovery excess-distance scale $\tau_D$. PDR is defined as
\begin{equation}
\begin{aligned}
\Delta d_r = \max(0,\; d_{\mathrm{post,act},r}-d^{\ast}_{\mathrm{post},r}), \\
p_r = \begin{cases}
\exp(-\Delta d_r/\tau_D), & s_r=1,\\
0, & s_r=0,
\end{cases} \\
PDR = \frac{1}{N_{\mathrm{dist}}}\sum_{r=1}^{N_{\mathrm{dist}}} p_r,
\end{aligned}
\label{eq:pdr}
\end{equation}
where $d_{\mathrm{post,act},r}$ and $d^{\ast}_{\mathrm{post},r}$ are the actual and reference remaining distances after disturbance $r$. Successful recovery loses credit exponentially with excess distance relative to $\tau_D$; failed recovery receives zero.
\end{itemize}

\subsection{Task Dimension Metrics}

Task flexibility is the ability to modify task plans when conditions change. The protocol defines the types of task changes expected within the domain and specifies the required response performance for each change.

\begin{itemize}[leftmargin=*]

\item \textbf{Task adaptation ability (TAA)} measures how quickly and reliably the robot responds to new task requirements. The protocol specifies the task-response normalization scale $\tau_a$. TAA is defined as
\begin{equation}
\begin{aligned}
TAA = \left(\frac{1}{N_{\mathrm{ta}}}\sum_{j=1}^{N_{\mathrm{ta}}} s_j\right) 
\times \exp\left(-\widetilde{\Delta t}/\tau_a\right), \\
\widetilde{\Delta t} = \operatorname{median}(\Delta t_j \mid s_j=1),
\end{aligned}
\label{eq:taa}
\end{equation}
where $N_{\mathrm{ta}}$ is the number of task changes, $s_j$ indicates successful adaptation, and $\Delta t_j$ is response time. As in OIR, combining adaptation success with response time requires the adaptation to be both reliable and timely.

\item \textbf{Plan reconfiguration capability (PRC)} measures whether replanning improves task execution. When the robot replans, PRC evaluates whether the new plan is better than the old one. For each replanning opportunity $j$, the improvement is calculated as
\begin{equation}
\Delta J_j = \frac{J^{\mathrm{pre}}_j - J^{\mathrm{post}}_j}{|J^{\mathrm{pre}}_j| + \epsilon},
\label{eq:prc_dj}
\end{equation}
where $J^{\mathrm{pre}}_j$ and $J^{\mathrm{post}}_j$ are task costs before and after replanning. The protocol specifies a minimum improvement $\theta$. PRC scores the quality of each change:
\begin{equation}
q_j = \max\left(0,\; \frac{2}{1+\exp(-\gamma(\Delta J_j-\theta))}-1\right),
\label{eq:prc_quality}
\end{equation}
The centered term gives zero credit at or below the required improvement $\theta$ and smoothly increasing credit above it; $\gamma$ controls transition sharpness. 

The overall PRC metric is given by
\begin{equation}
PRC = \frac{\sum_{j=1}^{N_{\mathrm{tr}}} C_j \, q_j}{\sum_{j=1}^{N_{\mathrm{tr}}} C_j},
\label{eq:prc}
\end{equation}
where $C_j$ assigns importance to replanning opportunity $j$ by the protocol, and $N_{\mathrm{tr}}$ is their count. More important replanning events therefore receive greater weight.

\item \textbf{Role reassignment efficiency (RRE)} measures how well the robot transfers responsibility during mission changes. The protocol specifies the transfer-time normalization scale $\tau_r$ and the stability window $\tau_{\mathrm{stab}}$ (minimum active time for a successful role transition). RRE is defined as
\begin{equation}
\begin{aligned}
RRE = \left(\frac{1}{N_{\mathrm{opp}}}\sum_{r=1}^{N_{\mathrm{opp}}} s_r\right) 
\times \exp\left(-\widetilde{\Delta t}/\tau_r\right), \\
\widetilde{\Delta t} = \operatorname{median}(\Delta t_r \mid s_r=1),
\end{aligned}
\label{eq:rre}
\end{equation}
where $N_{\mathrm{opp}}$ is the number of reassignment opportunities, $s_r=1$ when the new role remains stable for $\tau_{\mathrm{stab}}$, and $\Delta t_r$ is transfer time. The success--latency form rewards transfers that are both stable and timely.

\end{itemize}

\subsection{Interaction Dimension Metrics}

Interaction flexibility is the ability to respond to human requests and use communication channels required for shared operation~\cite{goodrich2008survey}. The protocol specifies which communication capabilities the domain needs and what response performance is required.

\begin{itemize}[leftmargin=*]
\item \textbf{Adaptation latency score (AL)} measures how quickly and reliably the robot responds to human commands. The protocol specifies the command-response normalization scale $\tau_{\mathrm{AL}}$. AL is defined as
\begin{equation}
\begin{aligned}
AL = \left(\frac{1}{N_{\mathrm{cmd}}}\sum_{j=1}^{N_{\mathrm{cmd}}} s_j\right) 
\times \exp\left(-\widetilde{\Delta t}/\tau_{\mathrm{AL}}\right), \\
\widetilde{\Delta t} = \operatorname{median}(\Delta t_j \mid s_j=1),
\end{aligned}
\label{eq:al}
\end{equation}
where $N_{\mathrm{cmd}}$ is the number of commands, $s_j$ indicates an observable response, and $\Delta t_j$ is the response time. The success--latency product prevents either fast but unreliable or reliable but excessively delayed responses from being scored highly.

\item \textbf{Robot initiative (RI)} measures whether the robot initiates interactions at the level the domain expects. Some domains want the robot to act independently; others want it to wait for human instruction. The protocol specifies the target initiative fraction $p_0$. RI is defined as
\begin{equation}
RI = \begin{cases}
p / p_0, & 0 \le p \le p_0,\\
(1-p) / (1-p_0), & p_0 < p \le 1,
\end{cases} \quad 0 < p_0 < 1,
\label{eq:ri}
\end{equation}
where $p$ is the observed robot-initiative fraction. The piecewise normalization gives $RI=1$ at the desired balance $p_0$ and decreases to zero at either extreme, penalizing both insufficient and excessive initiative.

\item \textbf{Modal utilization (MU)} measures whether the robot uses required communication channels reliably. The protocol specifies which communication channels the protocol needs. MU is defined as
\begin{equation}
MU = \frac{1}{N_{\mathrm{ch}}}\sum_{m=1}^{N_{\mathrm{ch}}} c_m \frac{a_m}{a_m+b_m+\epsilon},
\label{eq:mu}
\end{equation}
where $N_{\mathrm{ch}}$ is the number of required channels, $a_m$ and $b_m$ are successful and failed uses, and $c_m$ indicates support. Averaging channel reliability gives equal credit to each required modality, while unsupported channels contribute nothing (zero) to the use of the modality.
\end{itemize}

\textit{Human experience factors:} The interaction metrics measure response speed and communication capability; they do not themselves measure workload, trust, perceived safety, or user satisfaction. When such outcomes are research questions, {\em MDFI} should be paired with appropriate human-factor measures, such as NASA-TLX for workload~\cite{hart1988} or the Godspeed questionnaire for human-robot perception~\cite{bartneck2009}. The trust analysis reported later uses an existing single-item rating as external convergent evidence rather than as an {\em MDFI} interaction metric.

\subsection{Index Computation and Aggregation}

The active metrics defined above are normalized to $[0,1]$ and are equally weighted within each dimension to avoid introducing additional weighting assumptions:

\begin{equation}
F_k = \frac{1}{|S_k|}\sum_{m \in S_k} m,
\label{eq:profile}
\end{equation}
where $S_k$ is the set of active metrics.

The primary output is the {\em MDFI} profile:
\begin{equation}
\mathbf{MDFI} = \left[\begin{array}{c} F_{\mathrm{phys}}, F_{\mathrm{nav}} , F_{\mathrm{task}}, F_{\mathrm{int}} \end{array}\right] \in [0,1]^4.
\label{eq:mdfi_profile}
\end{equation}
The profile preserves dimension-specific strengths and weaknesses that averaging would obscure, supporting direct diagnosis of specific adaptation bottlenecks. When a single compact number is needed, an optional scalar score can be computed as:
\begin{equation}
F_{\mathrm{total}} = \mathbf{w}^T \mathbf{MDFI}, \quad \mathbf{w} \ge 0, \quad \sum_{i=1}^{4} w_i = 1,
\label{eq:mdfi_scalar}
\end{equation}
where $\mathbf{w}$ expresses protocol-specific dimension priorities. The linear combination preserves the normalized dimension scores while making those priorities explicit; scalar scores using different weights are therefore not directly comparable. For the hospital evaluation, we use equal dimension weights, $\mathbf{w}=[0.25,0.25,0.25,0.25]$, so that the optional scalar summarizes the complete profile without privileging one flexibility dimension.

The protocol also defines how to handle missing or failed metrics. If a domain requires a capability and the robot does not provide it, that metric scores zero. If the required data is unavailable for a run (e.g., a sensor failed), that metric is marked as unavailable for that run rather than counted as zero. If any dimension's score is unavailable, the scalar score is not computed for that run.


\section{Experiment Design}
\label{sec:experiment}

\begin{figure}[t]
\centering
\includegraphics[width=0.92\linewidth]{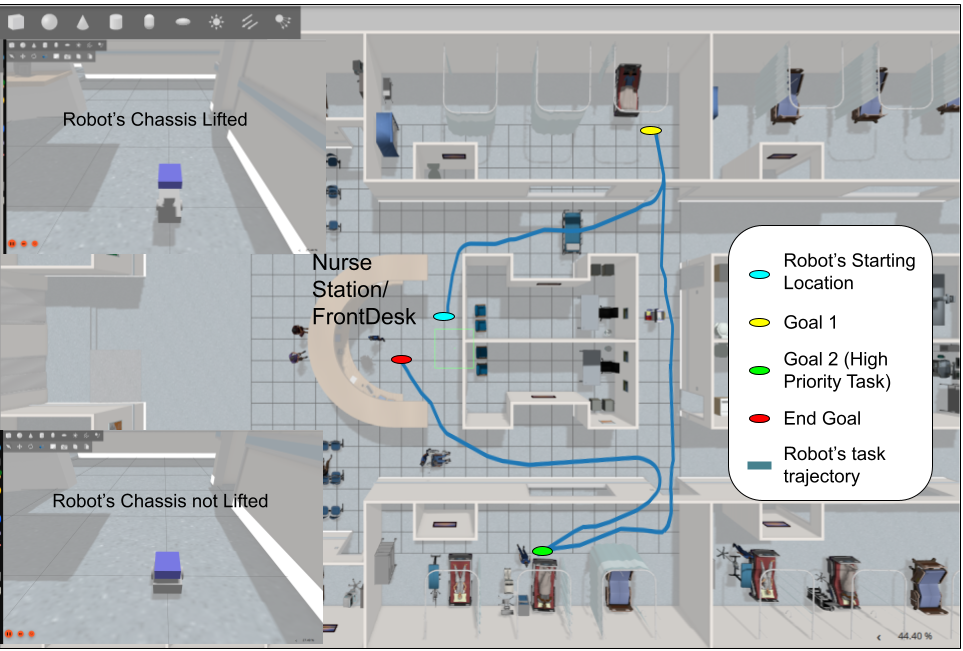}
\caption{\small Simulated hospital environment showing the transit/service chassis configurations, start pose, delivery goals, urgent delivery, and an example trajectory.}
\label{fig:environment}
\vspace{-2mm}
\end{figure}

\begin{table}[t]
\centering
\caption{\small Active {\em MDFI} metrics and fixed constants for the simulation hospital protocol.}
\label{tab:active_metrics_constants}
\footnotesize
\setlength{\tabcolsep}{3pt}
\renewcommand{\arraystretch}{1}
\begin{tabularx}{\columnwidth}{lXX}
\toprule
\textbf{Dimension} & \textbf{Active metrics} & \textbf{Protocol constants} \\
\midrule
Physical & MR, RV & $M=3$, $\omega_i=1$, $\delta_h=0.035$ m, $t_{\mathrm{hold}}=3$ s \\
Navigation & TEI, OIR, PDR & $\lambda=1.0$, $\tau_t=2.0$ s, $\tau_D=5.0$ m \\
Task & TAA, PRC & $\tau_a=1.0$ s, $\gamma=10$, $\theta=0$, $c_d=c_u=0.5$, $C_1=1$ \\
Interaction & AL, MU & $\tau_{\mathrm{AL}}=2.0$ s, $N_{\mathrm{ch}}=2$ \\
\bottomrule
\end{tabularx}
\vspace{-7mm}
\end{table}

\textbf{Design Factors} The first design factor adds capabilities sequentially. \textbf{NF (Non-Flexible Baseline)} uses fixed $0.50$~m morphology, the original task queue, and requester acknowledgment only; \textbf{PO (Physical Only)} adds chassis reconfiguration; \textbf{NB (No Broadcast)} additionally adds priority-aware replanning; and \textbf{FF (Full FlexBot)} additionally adds care-team broadcast. Thus, PO--NF, NB--PO, and FF--NB isolate the physical, task, and interaction capability additions, respectively. All configurations share the map, initial tasks, seed-conditioned perturbations, event definitions, log sources, and normalization constants. Task order differs only when priority-aware replanning changes it.

The second factor is navigation. \textbf{DE (Distance-efficient) and RA (Recovery-Aware)} are pre-frozen ROS-Nav2 configurations evaluated on the same robot, map, mission, disturbances, and non-navigation capabilities, differing only in the obstacle-clearance costmap penalty: DE uses a lower penalty to permit less conservative passage, whereas RA uses a higher penalty to preserve greater obstacle clearance. The labels describe design intent rather than outcome, and $\tau_t$ and $\tau_D$ are normalization anchors rather than pass/fail thresholds. The complete simulation comprises $4\times2\times5\times2=80$ runs (configuration $\times$ navigation profile $\times$ seed $\times$ repetition). Seeds, event times, timeouts, and randomized run order were frozen before collection. Capability analysis uses RA with adjacent configurations; navigation analysis compares DE and RA on the Full Flexibility (FF) capability.

\textbf{Simulation Setup and Scenaio} We instantiate {\em MDFI} in a hospital logistics scenario requiring transit/service morphology, recovery from corridor blockage, urgent-task reprioritization, requester acknowledgment, and care-team notification. The simulation protocol requires $0.30$~m transit height, $0.90$~m bedside-service height, recovery from blockage, urgent-before-routine service, and both communication channels. Table~\ref{tab:active_metrics_constants} lists the active metrics and scoring constants; protocol gates require goal error $\leq0.2$~m and height error $\leq0.035$~m. Together, these requirements, scoring constants, and gates instantiate $\mathcal{R}$, $\mathcal{U}$, and $\mathcal{G}$, respectively.

The robot starts from a fixed staging area (Fig.~\ref{fig:environment}), travels in the transit configuration, enters the service configuration only after stopping at a delivery goal, and returns to transit height before subsequent motion. A corridor blockage and later urgent request occur in seed-conditioned mission phases; after urgent service, the original task sequence resumes. If a delivery fails, the sequence continues so that every configuration is exposed to all required protocol events. Every attempt is recorded. Robot-performance failures remain valid observations; exact repeats are permitted only for documented infrastructure, initialization, instrumentation, or logging failures that prevent protocol execution or measurement. The simulation uses Gazebo, ROS2 Jazzy, and Nav2. RRE, RI, and SMI are inactive because the protocol does not require role transfer, variable initiative, or stiffness modulation. A delivery succeeds only when Nav2 reports success and the base is within $0.2$~m; final yaw is not scored. Physical-task success additionally requires transit height during commanded motion, low-clearance traversal, the $0.90$~m service height held for $3$~s at the goal, and return to transit height before subsequent motion. We use $\epsilon=10^{-8}$ throughout.

Logs contain robot transforms, velocity commands, chassis height, task/goal states, planner/recovery outputs, costmap events, and communication events. OIR recovery latency runs from blockage onset to resumed progress, but recovery receives success credit only if the disturbed navigation goal is subsequently completed. The interaction protocol requires requester acknowledgment and care-team notification ($N_{\mathrm{ch}}=2$); missing broadcast therefore reduces interaction score rather than invalidating a run.

For PRC, the robot pose is frozen at urgent-task injection, and both task orders are evaluated from that state using ROS Nav2-planned route lengths. With remaining-route distance $d_{\mathrm{rem}}$ and distance to the urgent task $d_{\mathrm{urg}}$,
\[
\bar d=\frac{d_{\mathrm{rem}}^{\mathrm{post}}}{d_{\mathrm{rem}}^{\mathrm{pre}}+\epsilon}, \qquad
\bar u=\frac{d_{\mathrm{urg}}^{\mathrm{post}}}{d_{\mathrm{urg}}^{\mathrm{pre}}+\epsilon},
\]
and $J^{\mathrm{pre}}=1$, $J^{\mathrm{post}}=0.5\bar d+0.5\bar u$. Each run has one required replanning opportunity ($N_{\mathrm{tr}}=C_1=1$); unchanged task order gives $PRC=0$.

\textbf{Experiment Hypotheses} We test three hypotheses. \textbf{H1:} a targeted capability addition produces its largest interpretable profile change in the corresponding {\em MDFI} dimension, while non-target changes reveal system coupling. \textbf{H2:} the frozen Distance-Efficient (DE) and Recovery-Aware (RA) profiles produce distinguishable efficiency, recovery, and mission-level signatures without requiring either profile to dominate every outcome. \textbf{H3:} higher navigation-flexibility scores are positively associated with human trust in robot performance.

For H1, identically seeded repetitions are paired and retained together. Seed-level target-dimension differences for PO--NF, NB--PO, and FF--NB are bootstrapped with 10,000 percentile resamples (random seed 42); the 2.5th and 97.5th percentiles form the 95\% CI. Non-target changes are descriptive. H2 compares FF--DE and FF--RA using navigation sub-metrics, $F_{\mathrm{nav}}$, mission duration, and trajectory length. For the historical physical dataset, $F_{\mathrm{nav}}$ is modeled using OLS with operating condition and repetition as predictors; an omnibus condition test is followed by Holm-adjusted pairwise contrasts. For H3, ratings linked to each robot trial are averaged to form one trial-level trust outcome, which is regressed on $F_{\mathrm{nav}}$ with operating condition and repetition as covariates. Both historical analyses use cluster-robust standard errors grouped by experimental session.

\begin{figure}[t]
\centering
\includegraphics[width=0.9\columnwidth]{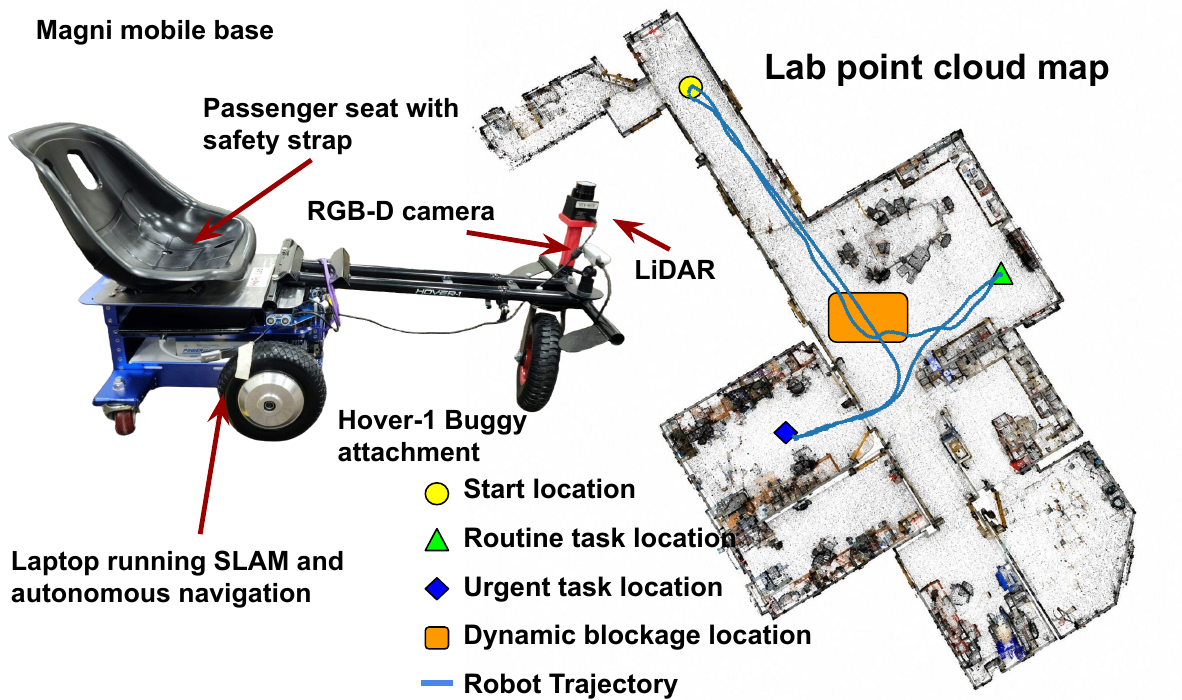}
\caption{\small Mobile robot and the map of the lab environment used in the physical robot navigation experiments, showing the routine-task, urgent-task, and dynamic-blockage locations.}
\label{fig:physical_robot}
\vspace{-4mm}
\end{figure}

\textbf{Real-world robot evaluation} Here, we conduct ten controlled trials using a mobile robot platform with manually set retracted/extended front-wheel/footrest states, where $\sigma$ denotes the base-to-front-wheel/footrest extension distance ($\sigma_{\min}=0.60$~m, $\sigma_{\max}=0.915$~m). The achieved ratio $1.525$ exceeds the physical-protocol requirement $M_{\mathrm{phys}}=1.5$, yielding $MR=1$; RV evaluates whether the requested state is used at the required mission stage. Because the mechanism is manually set, these trials demonstrate {\em MDFI} measurement of reconfigurable morphology rather than autonomous morphology actuation. Trials include routine navigation, human blockage, urgent-task reprioritization, return to the original task, and the same two interaction channels as in the simulation studies (Fig.~\ref{fig:physical_robot}).

For external navigation evaluation, we use a real-world MEDEVAC (emulating medical evacuation) experimental dataset (including motion logs and anonymized human subject data)  provided by the authors of \cite{11246558}: 165 retained robot trials across autonomous slow (AS, $0.30$~m/s), teleoperation (TO, $0.50$~m/s), and autonomous fast (AF, $0.75$~m/s). Because native planner/recovery topics were unavailable, TEI, OIR, and PDR are reconstructed from localization and motion logs under a separately defined physical protocol with reference distance $13.195$~m per leg, $\tau_t=2$~s, and $\tau_D=5$~m; 165 trials have complete $F_{\mathrm{nav}}$. The diagnostic structure is shared with the simulation study, but the normalization constants are specific to the historical physical protocol. The original study included 61 participants~\cite{11246558}; the final robot--human alignment retains 53 unique participants and 302 questionnaire submissions linked to those 165 trials. Trust uses the five-point item ``I trusted the robot to perform well as the task went on,'' with available ratings linked to each robot trial averaged to form the trial-level H3 outcome.


\section{Evaluation and Results}
\label{sec:results}

Results are organized by H1--H3. Event definitions and normalization constants remain fixed across conditions within each evaluation protocol; the historical physical study from \cite{11246558} uses its separately defined physical protocol.

\subsection{Adaptability Diagnosis}
\label{subsec:adaptability_results}

\begin{figure}[t]
\centering
\includegraphics[width=0.9\columnwidth]{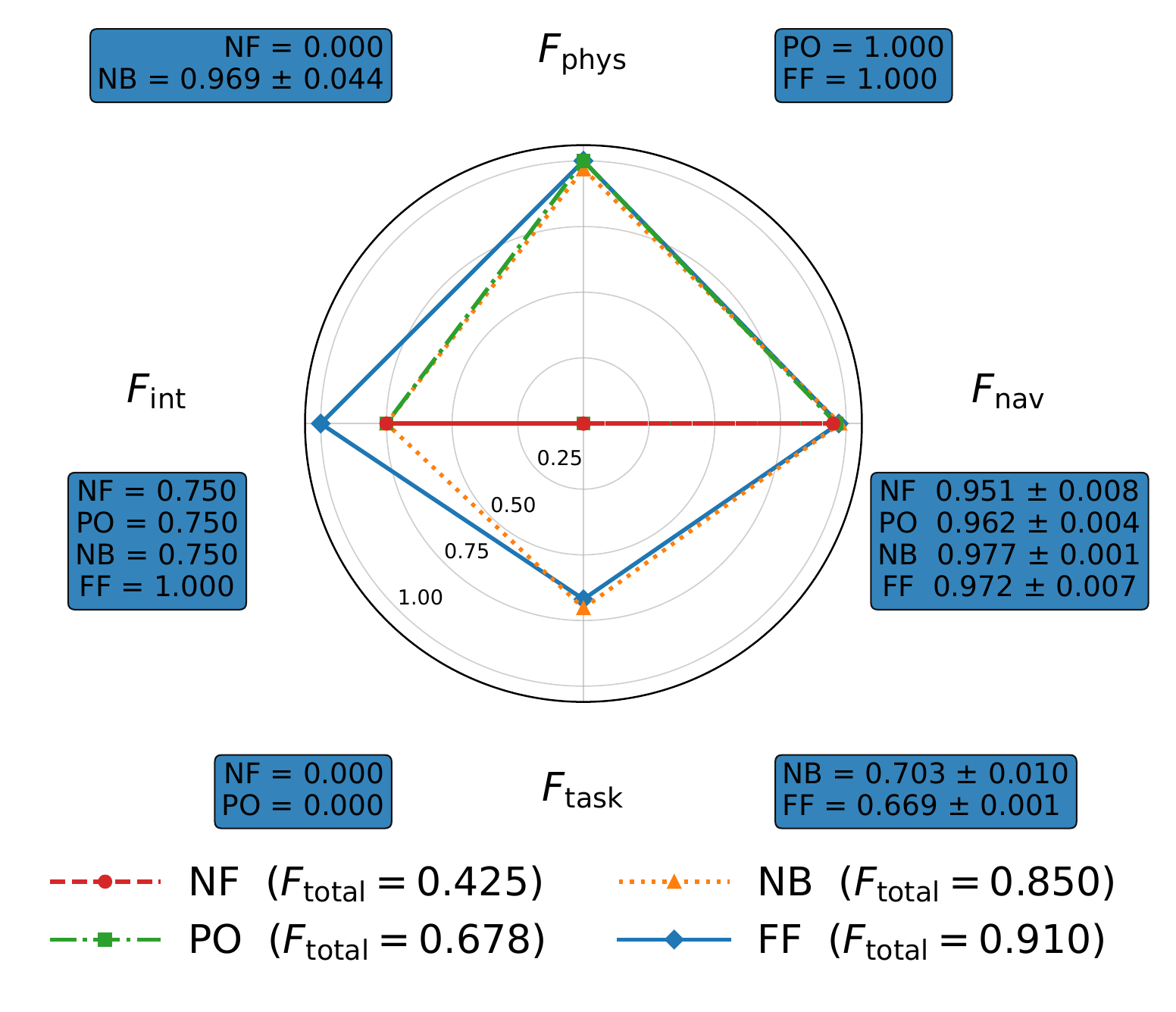}
\caption{\small {\em MDFI} profiles under fixed Recovery Aware navigation for NF, PO, NB, and FF.}
\label{fig:adaptability_radar}
\vspace{-5mm}
\end{figure}

Under fixed RA navigation (Table~\ref{tab:unified_mdfi_results}, Fig.~\ref{fig:adaptability_radar}), each capability addition produces its dominant change in the intended dimension. PO--NF increases $F_{\mathrm{phys}}$ by $1.000$ (95\% CI $[1.000,1.000]$), NB--PO increases $F_{\mathrm{task}}$ by $0.703$ ($[0.690,0.720]$), and FF--NB increases $F_{\mathrm{int}}$ by $0.250$ ($[0.250,0.250]$). Non-target changes expose cross-dimensional coupling. $F_{\mathrm{total}}$ rises from $0.425$ (NF--RA) to $0.678$ (PO--RA), $0.850$ (NB--RA), and $0.910$ (FF--RA), supporting H1.

\begin{table*}[t]
\centering
\caption{\small Unified {\em MDFI} and mission results. Simulation values are mean (SD) over 10 protocol-valid runs per configuration; Physical values are mean (SD) over 10 robot trials. $T$ and $D$ denote duration and trajectory length.}
\label{tab:unified_mdfi_results}

\footnotesize
\renewcommand{\arraystretch}{0.95}

\begin{tabular*}{\textwidth}
{@{\extracolsep{\fill}}lcccccc@{}}
\hline
\textbf{Metric} &
\textbf{NF--RA} &
\textbf{PO--RA} &
\textbf{NB--RA} &
\textbf{FF--RA} &
\textbf{FF--DE} &
\textbf{Physical} \\
\hline

MR  & .000 (.000) & 1.000 (.000) & 1.000 (.000) & 1.000 (.000) & 1.000 (.000) & 1.000 (.000) \\
RV  & .000 (.000) & 1.000 (.000) & .938 (.088) & 1.000 (.000) & .684 (.019) & 1.000 (.000) \\

\hline
TEI & .910 (.018) & .938 (.010) & .982 (.002) & .971 (.017) & .948 (.017) & .977 (.007) \\
OIR & .943 (.007) & .949 (.001) & .949 (.004) & .944 (.004) & .877 (.005) & .742 (.025) \\
PDR & 1.000 (.000) & 1.000 (.000) & 1.000 (.000) & 1.000 (.000) & 1.000 (.000) & 1.000 (.000) \\

\hline
TAA & .000 (.000) & .000 (.000) & .637 (.026) & .600 (.028) & .650 (.026) & .998 (.000) \\
PRC & .000 (.000) & .000 (.000) & .768 (.005) & .737 (.026) & .563 (.009) & .743 (.121) \\

\hline
AL  & 1.000 (.000) & 1.000 (.000) & 1.000 (.000) & 1.000 (.000) & 1.000 (.000) & .999 (.000) \\
MU  & .500 (.000) & .500 (.000) & .500 (.000) & 1.000 (.000) & 1.000 (.000) & .667 (.289) \\

\hline
$F_{\mathrm{phys}}$
 & .000 (.000)
 & 1.000 (.000)
 & .969 (.044)
 & 1.000 (.000)
 & .842 (.009)
 & 1.000 (.000) \\

$F_{\mathrm{nav}}$
 & .951 (.008)
 & .962 (.004)
 & .977 (.001)
 & .972 (.007)
 & .942 (.007)
 & .906 (.009) \\

$F_{\mathrm{task}}$
 & .000 (.000)
 & .000 (.000)
 & .703 (.010)
 & .669 (.001)
 & .607 (.013)
 & .871 (.061) \\

$F_{\mathrm{int}}$
 & .750 (.000)
 & .750 (.000)
 & .750 (.000)
 & 1.000 (.000)
 & 1.000 (.000)
 & .833 (.145) \\

\textbf{$F_{\mathrm{total}}$}
 & \textbf{.425 (.002)}
 & \textbf{.678 (.001)}
 & \textbf{.850 (.014)}
 & \textbf{.910 (.002)}
 & \textbf{.848 (.001)}
 & \textbf{.902 (.039)} \\

\hline
$T$ (s)
 & 584.8 (7.7)
 & 698.3 (14.1)
 & 753.9 (5.7)
 & 754.1 (1.1)
 & 578.6 (0.2)
 & 142.3 (33.4) \\

$D$ (m)
 & 148.9 (2.0)
 & 164.6 (0.9)
 & 182.3 (1.1)
 & 182.0 (1.1)
 & 186.9 (1.1)
 & 25.9 (11.1) \\

\hline
\end{tabular*}

\vspace{-2mm}
\end{table*}

\subsection{Navigation Design Comparison}
\label{subsec:planner_results}

Under FF, RA achieves higher $F_{\mathrm{nav}}$ than DE ($0.972$ vs.\ $0.942$), with higher TEI ($0.971$ vs.\ $0.948$) and OIR ($0.944$ vs.\ $0.877$); PDR is identical ($1.000$). DE completes the mission $175.5$~s faster ($578.6$ vs.\ $754.1$~s). The controlled costmap change therefore yields a mission-speed versus navigation-efficiency/recovery tradeoff, supporting H2 without implying universal superiority. Differences outside $F_{\mathrm{nav}}$ are retained as realized system coupling; $F_{\mathrm{total}}$ is therefore not attributed to navigation alone. 

\subsection{Real-world Evaluation}

Across the 10 robot trials, the resulting profile is $[F_{\mathrm{phys}},F_{\mathrm{nav}},F_{\mathrm{task}},F_{\mathrm{int}}]=[1.000,0.906,0.871,0.833]$ with $F_{\mathrm{total}}=0.902$. Table~\ref{tab:unified_mdfi_results} reports all sub-metrics; notable values include $PRC=0.743\pm0.121$, $TEI=0.977\pm0.007$, $OIR=0.742\pm0.025$, and $PDR=1.000\pm0.000$, demonstrating operation of the complete scoring pipeline on physical robot logs.

Across the 165 complete historical trials (Table~\ref{tab:physical_validation}), operating condition significantly affected $F_{\mathrm{nav}}$ ($F(2,28)=116.9$, $p<0.001$). Holm-adjusted pairwise contrasts showed AS$>$TO ($\Delta=0.014$, adjusted $p=0.033$), AS$>$AF ($\Delta=0.083$, adjusted $p<0.001$), and TO$>$AF ($\Delta=0.069$, adjusted $p<0.001$). Supporting H3, higher $F_{\mathrm{nav}}$ was positively associated with trial-level mean trust after adjustment for operating condition and repetition (coefficient $5.805$, 95\% CI $[0.895,10.716]$, $p=0.022$). Mean trust was $4.43$, $3.99$, and $3.64$ for AS, TO, and AF, respectively, providing convergent evidence that the navigation diagnostic relates to human-perceived trust.

\begin{table}[t]
\centering
\caption{\small Physical navigation metrics and trial-level perceived trust (mean $\pm$ SD) for robot metrics; AS: $n=55$, TO: $n=57$, AF: $n=53$).}
\label{tab:physical_validation}
\begin{tabular}{lccc}
\hline
Metric & AS & TO & AF \\
\hline
TEI & $0.978\pm0.049$ & $0.984\pm0.014$ & $0.907\pm0.065$ \\
OIR & $0.967\pm0.089$ & $0.903\pm0.103$ & $0.788\pm0.067$ \\
PDR & $0.978\pm0.011$ & $0.994\pm0.008$ & $0.977\pm0.029$ \\
$F_{\mathrm{nav}}$ & $0.974\pm0.033$ & $0.960\pm0.036$ & $0.891\pm0.037$ \\
\hline
Perceived Trust \cite{11246558} & 4.43 & 3.99 & 3.64 \\
\hline
\end{tabular}
\vspace{-3mm}
\end{table}

\textit{Weight sensitivity:} Across 50,000 Dirichlet$(1,1,1,1)$ weight vectors, FF has the highest $F_{\mathrm{total}}$ in 85.6\% of cases and the full NF $<$ PO $<$ NB $<$ FF ordering holds in 84.8\%, indicating that the reported ordering is not solely an artifact of equal dimension weights.


\section{Analysis}
\label{sec:discussion}

The results support the central purpose of {\em MDFI}: diagnosing which system function limits adaptation rather than reporting only whether a mission succeeded or how long it took. Protocol gates determine whether minimum requirements are met, whereas normalized dimension scores quantify adaptation quality. H1 provides intervention-based evidence for this diagnostic structure: chassis reconfiguration, priority-aware replanning, and broadcast communication produced their largest interpretable changes in physical, task, and interaction flexibility, respectively. Non-target changes are not treated as measurement failure; they expose system coupling. The relevant diagnostic property is therefore localization of the dominant intervention effect while preserving downstream interactions among dimensions.

The H2 comparison further illustrates this distinction. DE completes the mission substantially faster, whereas RA achieves higher TEI, OIR, and $F_{\mathrm{nav}}$. Because the profiles differ only in the frozen obstacle-clearance costmap penalty, the result identifies a mission-speed versus navigation-efficiency/recovery tradeoff under otherwise controlled conditions. Changes that propagate into physical or task scores remain visible in the full profile, while the navigation sub-metrics and $F_{\mathrm{nav}}$ provide the direct subsystem comparison. Thus, {\em MDFI} supports design diagnosis without reducing the comparison to a universal winner.

Physical evaluation provides complementary evidence beyond simulation. The 10-run navigation study demonstrates extraction of the complete {\em MDFI} profile from physical robot logs, while the historical MEDEVAC dataset independently evaluates the navigation dimension under three operating modes. The significant operating-condition effect on $F_{\mathrm{nav}}$, with the largest separation involving AF, together with the positive adjusted association between $F_{\mathrm{nav}}$ and perceived trust, provides convergent evidence that the navigation diagnostic captures meaningful variation related to human-perceived trust in this dataset. OIR contributes strongly to mode separation while PDR remains high across modes. These findings support the applicability of the navigation diagnostic in this separate physical setting, but do not establish universal generalization across platforms or deployment domains.

Several limitations define the scope of these conclusions. Capability ablations were performed primarily in simulation, and the physical prototype uses manually actuated morphology; the historical MEDEVAC metrics were reconstructed from localization and motion logs under a separately calibrated physical protocol, and the trust analysis uses a single-item rating rather than a complete human-factors instrument. Protocol calibration remains domain-specific: fair numerical comparison requires the same protocol across compared configurations, because active metrics and normalization anchors are defined by the domain protocol. SMI and RI were not exercised because stiffness modulation and variable initiative were not required by the hospital protocol. Finally, the present evidence concerns an indoor mobile service robot; other embodiments may require additional metrics or revised dimension boundaries. Future work should therefore extend {\em MDFI} across robot platforms, environments, autonomously actuated morphology, and additional protocol instantiations.


\section{Conclusion}

This paper introduced a novel multi-dimensional flexibility index ({\em MDFI}), a protocol-based diagnostic framework for evaluating robot flexibility across physical, navigation, task, and interaction dimensions. By converting domain requirements into normalized metrics, explicit scoring anchors, and a diagnostic profile, {\em MDFI} localizes adaptation bottlenecks that mission success or completion time alone cannot identify. Controlled capability additions produced the intended dimension-specific intervention signatures, while the DE--RA comparison separated a mission-speed advantage from stronger protocol-level navigation and recovery scores and exposed downstream system coupling. Ten physical robot trials demonstrated implementation of the complete metric pipeline on hardware, and an independent physical navigation dataset showed a positive association between $F_{\mathrm{nav}}$ and human-perceived trust. The four-dimensional profile remains the primary output, with $F_{\mathrm{total}}$ serving as an optional protocol-weighted summary. These results support {\em MDFI} as a protocol-conditioned diagnostic framework for robot flexibility and motivate broader validation across robot platforms and deployment domains.

\vspace{-3mm}

\bibliographystyle{IEEEtran}
\bibliography{newreferences_used}

\end{document}